# Fusing Zero-Shot Foundation Model Forecasts with Arrival Hazards for Serverless Keep-Alive Decisions

Ziyan Sui
University of California, San Diego
La Jolla, USA

Yunqing Ma
University of Southern California
Los Angeles, USA

Chenhao Liu
Columbia University
New York, USA

Leyi Du
Rice University
Houston, USA

Tong Xia*
University of Wisconsin-Madison
Madison, USA

***Abstract*—Serverless platforms mitigate cold starts by keeping idle applications in memory, which incurs memory costs. Pretrained time series foundation models could supply the forecasts behind keep-alive decisions without platform-specific training, yet their reported accuracy on cloud workloads is poor. We evaluate these models in terms of downstream decision cost rather than forecasting error. We derive the keep-alive rule that is optimal under a minute-level cost model, estimate invocation probabilities from predictive quantiles, and propose FM-Warm, which fuses an hourly zero-shot forecast with a minute-level arrival hazard estimated from each application's invocation history. The decision layer is calibrated on platform data and requires three globally fitted scalars per trace and one online bias per application. On 2,000 applications from Azure and 1,000 functions from Huawei, FM-Warm lowers the geometric-mean cost over eight cold-start weights by 47% and 64% relative to a tuned hybrid histogram, and by 17% on both traces relative to the hazard alone. It performs comparably to the same fusion with a gradient-boosted model trained on platform data. Among the eight forecasters compared, the Brier score of the invocation probability is strongly correlated with decision cost, whereas the mean absolute scaled error is not.**

## I. Introduction

Serverless platforms start a function instance only when a request arrives. If no warm instance exists, the request waits until a sandbox, the code, and the runtime are ready. The number and duration of these cold starts depend on trigger type, runtime language, and resource allocation [1]. Operators therefore keep idle applications in memory for some time after an invocation.

The reference solution is the hybrid histogram policy [2]. It records the idle times of each application, unloads the application after an invocation, and loads it again shortly before the next one is likely. Later systems replace the histogram with learned predictors, which have to be trained and maintained on each platform's own data. Pretrained time series foundation models such as Chronos promise to remove that step, since they return predictive quantiles for series they have never seen [3]. On cloud data, however, several of these models were consistently outperformed by simple linear baselines [4].

These findings are based on forecasting errors. A keep-alive controller instead needs the probability of at least one invocation in the next minute, which it compares with a threshold that is often 2% or less. An accurate forecast of the number of invocations does not imply that such small probabilities are accurate. We therefore ask whether zero-shot forecasts can support keep-alive decisions and what else they require.

Experiments on two public traces show that their effectiveness depends on the decision mechanism. Keeping an application warm whenever the median forecast reaches one invocation costs 7.9 times as much as a tuned hybrid histogram on the Azure trace and 2.9 times as much on the Huawei trace. With a cost-based threshold, calibrated probabilities, and four days of context, the same pretrained model costs 29% and 40% less than that histogram. Refreshed only once an hour, it still cannot react to the most recent minutes. Per-application arrival statistics can, so we fuse the two. Our contributions are:

- We link predictive quantiles to the optimal rule of a minute-level cost model and show that, among eight forecasters, the Brier score ranks decision cost far better than the mean absolute scaled error (MASE).
- We propose FM-Warm, which fuses hourly zero-shot forecasts with a minute-level arrival hazard. Its decision layer, unlike the forecasts, is calibrated on platform data.
- On 3,000 applications, the geometric-mean cost of FM-Warm is 47% and 64% below that of the tuned hybrid histogram and 17% below that of the hazard.

## II. Methodological Foundations

### *A. Keep-Alive and Prewarming*

FaasCache treats keep-alive as a caching problem and applies greedy-dual eviction [5]. IceBreaker estimates the time-varying probability of the next invocation and uses it to warm a function on either a high-end or a low-end server [6]. Aquatope prewarms containers with Bayesian models that account for uncertainty [7]. SPES loads and unloads instances according to categories of invocation patterns [8]. These predictors are fitted to the platform on which they run, whereas FM-Warm relies on a model pretrained elsewhere.

† These authors contributed equally to this work and share first authorship.
* Corresponding author.

Elastic scaling and resilient service configuration combine an operating target with feedback about current load [9], [10], [11]. A keep-alive policy acts before that feedback arrives. Each extra minute buys protection against an arrival whose timing is still unknown.

Contention and changing service dependencies complicate estimates of the time lost on a miss [12], [13], [14]. An invocation trace can establish that an application was cold. Attributing the observed delay to loading alone would require additional telemetry.

### *B. Foundation Models and Decision Quality*

Toto was pretrained on a mixture of observability, open, and synthetic data and performs well on an observability benchmark [15], but this evidence again rests on forecasting error. A lower prediction error need not give a better decision, and models have been trained directly on the downstream loss for this reason [16]. We leave the forecaster untouched and work on its output with logistic recalibration, as used for classifiers [17], and a threshold update derived from adaptive conformal inference [18].

Hierarchical demand forecasts and variance warnings use information shared across series to interpret local fluctuations [19], [20]. For an intermittent application, even a small change in the estimated mass at zero can reverse the decision.

Conditional matching and structured multimodal analysis rely on preserving the correspondence between an observation and its context [21], [22], [23]. Here that correspondence is temporal. The same daily count can describe a single burst or evenly spaced requests.

Position effects and missing context can obscure what a predictor learns from a window [24], [25]. Comparing the forecast with an elapsed-time estimate helps distinguish the information in the full history from the information in the current gap.

## III. FM-Warm

As shown in Fig. 1, two predictors estimate the probability of an invocation in the coming minute, a small decision layer fuses and corrects them, and a threshold derived from the cost model decides whether the application stays in memory.

### *A. Cost Model and Optimal Rule*

Time is divided into minutes. Let $y_{a,t} = 1$ if application $a$ receives at least one invocation in minute $t$, which we call an active minute, and let $w_{a,t} = 1$ if the controller, using only data from before $t$, keeps it in memory. An active minute without a warm instance counts as one cold start, and a warm minute without an invocation counts as idle memory. The total cost is

$$C(\rho) = \sum_{a,t} \left[ m_a w_{a,t} (1 - y_{a,t}) + \rho (1 - w_{a,t}) y_{a,t} \right] \quad (1)$$

where $m_a$ is the memory of application $a$ relative to the average application. The parameter $\rho$ states how many idle minutes of an average application one cold start is worth.

Streaming a KV cache from a peer offers a way to recover state after eviction [26]. A remote transfer costs time even when it avoids recomputation. Its benefit depends on how much state the next invocation can reuse. In our model a cheaper recovery lowers the effective cost of a cold minute and reduces the incentive to retain state.

Hierarchical scheduling can migrate a workload between resource pools [27]. A migrated application may occupy different fractions of the available memory at its source and destination. Charging every resident application the same rate would hide this difference. The relative memory term makes the occupancy cost explicit for a fixed placement.

Hybrid partitioning of inference changes the amount of model state held at each site [28]. A small partition can be inexpensive to retain even when the full model is large. Conversely, its reload time may also be short. Both effects enter the break-even calculation through the costs of residency and recovery.

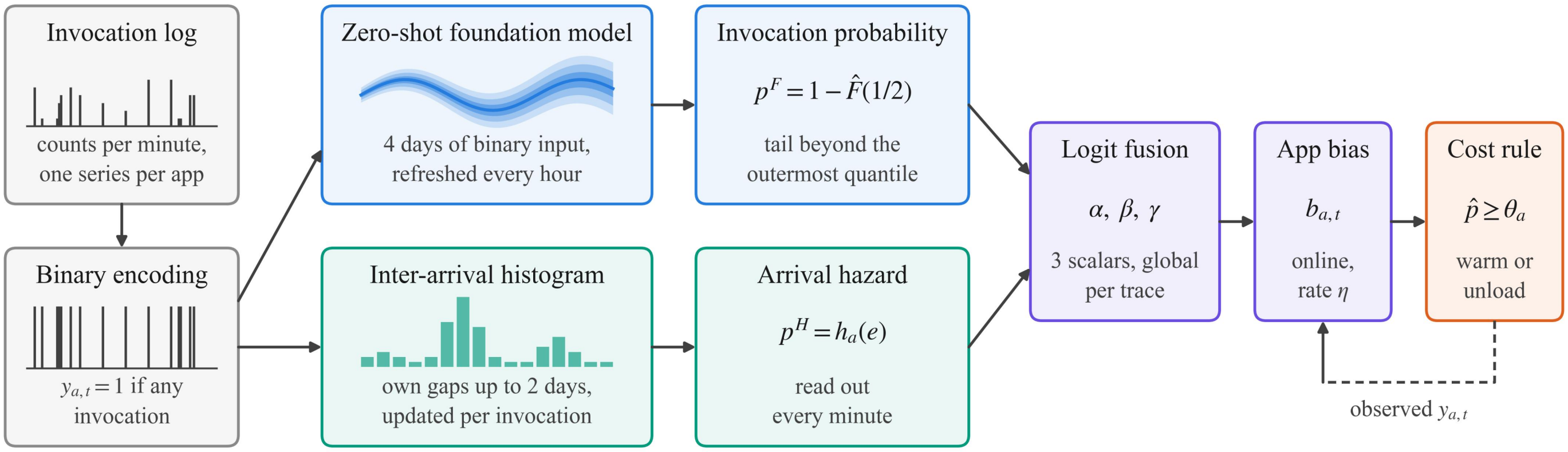

Fig. 1. Overview of FM-Warm. The upper path is refreshed every hour and the lower path every minute. Curves and bars are schematic.

Let $p_{a,t}$ be the probability that $y_{a,t} = 1$. Staying warm then costs $m_a(1 - p_{a,t})$ in expectation and unloading costs $\rho p_{a,t}$. The rule that minimizes the expected cost follows directly:

$$w_{a,t} = 1 \Leftrightarrow p_{a,t} \geq \theta_a = \frac{m_a}{m_a + \rho} \tag{2}$$

For an average application the threshold in (2) is 0.020 at $\rho = 50$ and 0.002 at $\rho = 500$, so decisions depend on small probabilities, about which a point forecast says little. The rule is optimal only under (1), which ignores execution time, concurrency, prewarming delay, start-up work, and switching costs.

Carbon-aware network splitting introduces a time-dependent cost of running each partition [29]. A minute of residency could then have a different price at different hours. The threshold would change even if the arrival probability stayed constant. Holding prices fixed here isolates the effect of the two predictors.

## *B. Invocation Probability from Zero-Shot Forecasts*

Every hour the foundation model receives the last four days of each application as the binary series $y_{a,t}$ and returns quantiles $q_1 \leq \ldots \leq q_K$ at levels $\tau_1 < \ldots < \tau_K$ for each of the next 60 minutes. We interpolate them linearly into a distribution function $\widehat{F}_{a,t}$ and read the invocation probability at one half:

$$p^F_{a,t} = 1 - \widehat{F}_{a,t}(1/2) \tag{3}$$

If $q_K \leq 1/2$, which is common for sparse applications, interpolation only bounds the probability in (3) by $1 - \tau_K$ from above. We then use an exponential or a power-law tail:

$$p^F_{a,t} = (1 - \tau_K) \begin{cases} \exp\left[-(1/2 - q_K)/\nu\right] \\ \left[(q_K - q_m)/(1/2 - q_m)\right]^2 \end{cases} \tag{4}$$

where $q_m$ is the median and $\nu = (q_K - q_m)/\ln[0.5/(1 - \tau_K)]$ fits the exponential to the median and $q_K$. The lower end is treated symmetrically. If $q_m$ and $q_K$ are both zero, the scale vanishes. With floors of $10^{-3}$ for $\nu$ and $10^{-6}$ for $q_K - q_m$, (4) then falls to the lower clip of $10^{-9}$, which our main model reaches in 0.03% of the test minutes on Huawei and never on Azure. Validation picks one form per model and trace, for our main model the power law on Azure and the exponential on Huawei, although their validation costs differ by less than 0.01%. The tail matters more when quantile levels are few. Chronos-Bolt provides quantiles up to the 0.9 level, and on Huawei its 48M version costs 9.13 times the tuned histogram without the tail and 2.76 times with it.

Schema-aware extraction and verification of financial statements illustrate the value of checking units before combining estimates [30], [31]. The hourly output and the gap counts likewise need a common event definition, at least one invocation in the next minute.

A position effect can enter even a single model pass [32]. Comparing the same horizon across applications prevents an apparent difference in activity from simply reflecting different distances to the forecast origin.

## *C. Arrival Hazard*

The second signal comes from the application itself. Let $n_a(e)$ be the number of past gaps of exactly $e$ minutes between active minutes, and $N_a(e)$ the number of gaps of at least $e$ minutes. If the last active minute was $e$ minutes ago, we estimate the probability of an invocation now as

$$p^H_{a,t} = h_a(e) = \frac{n_a(e) + c\, r_a}{N_a(e) + c} \tag{5}$$

where $r_a$ is the share of active minutes so far and $c = 0.3$ is a prior weight chosen on validation data. Gaps of up to two days are counted. Unlike a histogram policy, which derives one window per application, (5) yields a probability for every minute.

Joint reuse of vector caches and KV state distinguishes several ways in which a request can benefit from earlier work [33]. A new invocation may reuse only part of the stored state. Binary activity records the opportunity for reuse without identifying its extent. The hazard therefore estimates demand for the application as a whole.

Memory refresh and coordination between planning and execution condition reuse on how long information remains useful [34], [35], [36]. For a waiting application, surviving another idle minute is itself new information about the next request.

## *D. Fusion and Online Bias*

The two probabilities are fused on the logit scale:

$$\operatorname{logit} \widetilde{p}_{a,t} = \alpha \operatorname{logit} p^F_{a,t} + \beta \operatorname{logit} p^H_{a,t} + \gamma \tag{6}$$

The three scalars in (6) are global. They are fitted once per trace by logistic regression on the validation days, with $\alpha$ and $\beta$ equal to 0.76 and 0.43 on Azure and to 0.64 and 0.67 on Huawei. To keep logits finite, the hazard is clipped to $[10^{-6}, 1 - 10^{-6}]$ and every other probability to $[10^{-9}, 1 - 10^{-7}]$. To remove errors specific to an application, we add a bias that starts at zero and is updated after every minute:

$$\widehat{p}_{a,t} = \sigma\left(\operatorname{logit} \widetilde{p}_{a,t} + b_{a,t}\right) \tag{7}$$

$$b_{a,t+1} = b_{a,t} + \eta\left(y_{a,t} - \widehat{p}_{a,t}\right) \tag{8}$$

Here $\sigma$ is the logistic function. Together, (7) and (8) amount to online gradient descent on the log loss. A larger step also raises the probability after each invocation, so part of the benefit is recency. Validation selects $\eta = 0.3$ for Azure and 0.1 for Huawei.

Joint cut-layer scheduling and low-rank adaptation couple placement with changes to the predictor [37]. Either change could affect an end-to-end cost comparison. Here the forecaster remains frozen. Fitting three scalars on validation days confines adaptation to the link between its output and the arrival hazard.

Asynchronous updates on heterogeneous clients and calibration under a shifted reference population raise a common question about whose errors drive a correction [38], [39], [40]. A burst of invocations can supply closely spaced evidence while a long idle spell supplies repeated zeros.

### *E. Tracking a Cold-Start Target*

An operator may instead fix a target $\kappa$ for the minute-level cold-start rate, the share of active minutes that find the application unloaded. The threshold on logit $\tilde{p}_{a,t}$ then becomes a per-application variable $s_{a,t}$, updated only in active minutes:

$$s_{a,t+1} = s_{a,t} + \lambda \, y_{a,t} \left( \kappa - (1 - w_{a,t}) \right) \tag{9}$$

All applications start from the $\kappa$-quantile of the logits in active minutes of days 2 to 4. The step $\lambda$ is chosen on validation data from 0.03, 0.1, 0.3, 1, 3, and 10 to save idle memory while staying close to the target. Updating in every minute, as in adaptive conformal inference, would count silent minutes as successes and raise the threshold until the application is rarely warm. With the factor $y_{a,t}$ in (9), the achieved rate $\hat{\kappa}_a$ over $n$ active minutes satisfies $|\hat{\kappa}_a - \kappa| = |\Delta s_a|/(\lambda n)$, where $\Delta s_a$ is the net change of the threshold. This change is bounded, because the clipped logits span a finite range and the threshold rises whenever it is below that range and falls whenever it is above. The deviation thus vanishes as $n$ grows, but it can be large for applications with few active minutes.

Runtime constraints and guarded configuration changes distinguish an operator's admissible actions from a model's preferred action [41], [42], [43]. A cold-start target supplies a measurable operating criterion for evaluating this distinction.

## IV. EXPERIMENTAL SETUP

We use two public traces of per-minute invocation counts. The Azure Functions trace from 2019 covers 14 days and is aggregated by application. The 44 sampled applications without a memory record receive the median. From the Huawei trace published in 2023 [44] we take days 7 to 20 at function level. It has no memory data, so all functions are given equal size. Candidates need at least three active minutes in the first four days, which leaves 19,161 of 24,274 applications in Azure and 4,341 of 5,093 functions in Huawei. We draw equal numbers from each decile of invocation volume, 2,000 from Azure and 1,000 from Huawei, and refer to all of them as applications. Active minutes make up 22.8% of all application-minutes in Azure but only 2.7% in Huawei, where 752 of the 1,000 functions are timers with a period above four hours.

Evidence-verified incident analysis links a suspected cause to observations at the affected service [45]. The traces used here expose demand at minute resolution. They cannot identify whether a particular slow response arose from model loading or a downstream dependency. We consequently score missed active minutes separately from any claim about observed end-to-end latency.

Day 1 supplies only history, trained predictors use targets from days 2 to 4, days 5 to 7 are for validation, and days 8 to 14 for testing. All thresholds, hyperparameters, and model choices are fixed on the validation days. We set $\rho$ to 2, 5, 10, 20, 50, 100, 200, and 500 and report the geometric mean of the eight cost ratios to the tuned hybrid histogram. Values below 1 are better. The 95% confidence intervals come from 1,000 paired bootstrap resamples of the applications.

Self-checking and confidential inference can impose additional validation or execution costs [46], [47]. Holding the trace and day boundaries fixed makes the comparison independent of how a particular deployment implements those checks.

The reactive baselines are a fixed keep-alive window, set to 10 minutes or tuned, and the hybrid histogram, used with its default parameters or tuned over 450 combinations of range, percentiles, and ARIMA margin. Tuning is done separately for each $\rho$. Two predictors are trained on platform data, a global linear model on the last 1,440 minutes and LightGBM with 27 lag, rate, recency, and calendar features fitted to six million samples. Both are refreshed hourly, LightGBM also every 10 minutes.

On the zero-shot side we test seven released checkpoints with 9 to 473 million parameters, namely Chronos-Bolt (tiny, small, base), Chronos-2, and Chronos-3 (tiny, small, base). Validation selects Chronos-3-small with a four-day binary context and hourly refresh on both traces, and this main model is what zero-shot FM means below. Chronos-3 returns 103 quantile levels from 0.001 to 0.999, and its published training sources include virtual machine traces from Azure but neither of our traces [48]. Every predictor passes through the same decision layer of logistic recalibration, online bias, and rule (2). Forecasts are computed on one RTX 3080 GPU.

## V. RESULTS

### *A. Overall Cost*

Table I gives the main result and Fig. 2 the underlying trade-off. The cost of FM-Warm is 0.530 of that of the tuned hybrid histogram on Azure and 0.361 on Huawei. It is lower at all eight values of $\rho$, although the margin narrows as cold starts are weighted more heavily. On Azure the ratio rises from 0.29 at $\rho = 2$ to 0.82 at $\rho = 500$, and on Huawei from 0.18 to 0.49.

TABLE I. COST RELATIVE TO THE TUNED HYBRID HISTOGRAM

| Policy | Azure [95% CI] | Huawei [95% CI] |
| --- | --- | --- |
| Fixed window, 10 min | 2.372 [2.247, 2.525] | 4.620 [3.979, 5.388] |
| Fixed window, tuned | 1.460 [1.411, 1.514] | 2.772 [2.433, 3.189] |
| Hybrid histogram, default | 1.373 [1.346, 1.401] | 4.053 [3.548, 4.746] |
| Hybrid histogram, tuned | 1 | 1 |
| Linear model | 0.741 [0.708, 0.771] | 0.690 [0.569, 0.811] |
| LightGBM, hourly | 0.631 [0.603, 0.658] | 0.421 [0.342, 0.498] |
| LightGBM, every 10 min | 0.586 [0.560, 0.610] | 0.402 [0.323, 0.476] |
| Arrival hazard | 0.636 [0.613, 0.659] | 0.434 [0.350, 0.512] |
| Zero-shot FM | 0.624 [0.598, 0.651] | 0.517 [0.433, 0.602] |
| LightGBM + hazard | 0.549 [0.525, 0.572] | 0.359 [0.282, 0.430] |
| FM-Warm | 0.530 [0.507, 0.553] | 0.361 [0.283, 0.435] |

The results at $\rho = 50$ further illustrate this trade-off. Idle memory is measured relative to the fixed 10-minute window, and the minute-level cold-start rate is averaged over applications. On Azure, FM-Warm needs 0.43 units of idle memory against 0.86 for the tuned histogram at a similar cold-start rate (14.7% against 15.2%). On Huawei both quantities fall, idle memory from 0.58 to 0.23 and the cold-start rate from 7.4% to 2.3%. Fig. 2 instead sums cold minutes over all applications. By this count FM-Warm has 9% more than the histogram on Azure and 32% fewer on Huawei. Neither measure counts individual requests, several of which may be delayed in one cold minute.

Two paired comparisons show where the gain comes from. Relative to the hazard with the same decision layer, the cost ratio of FM-Warm is 0.833 [0.819, 0.848] on Azure and 0.832 [0.777, 0.873] on Huawei, so the pretrained model adds information that gap statistics do not capture. Relative to the same fusion with LightGBM in place of the foundation model, the ratio is 0.966 [0.959, 0.975] and 1.005 [0.991, 1.018]. A forecast that was never trained on the platform can therefore replace one that was. The foundation model alone ties with hourly LightGBM on Azure, with a ratio of 0.990 [0.969, 1.012], and is more expensive on Huawei, with a ratio of 1.228 [1.161, 1.325].

## *B. What Makes Zero-Shot Forecasts Usable*

Table II adds the components one at a time, starting from Chronos-3-small with one day of raw counts. The median rule fails because the median is mostly zero even when an invocation may still arrive. Rule (2) removes most of this loss. Recalibration helps more on Huawei, where the four-day context then brings the ratio from 1.334 to 0.600. The binary encoding alone does not explain this step, as it gives 0.824 and 1.359 with one day of context. Fusion and the online bias reduce cost further.

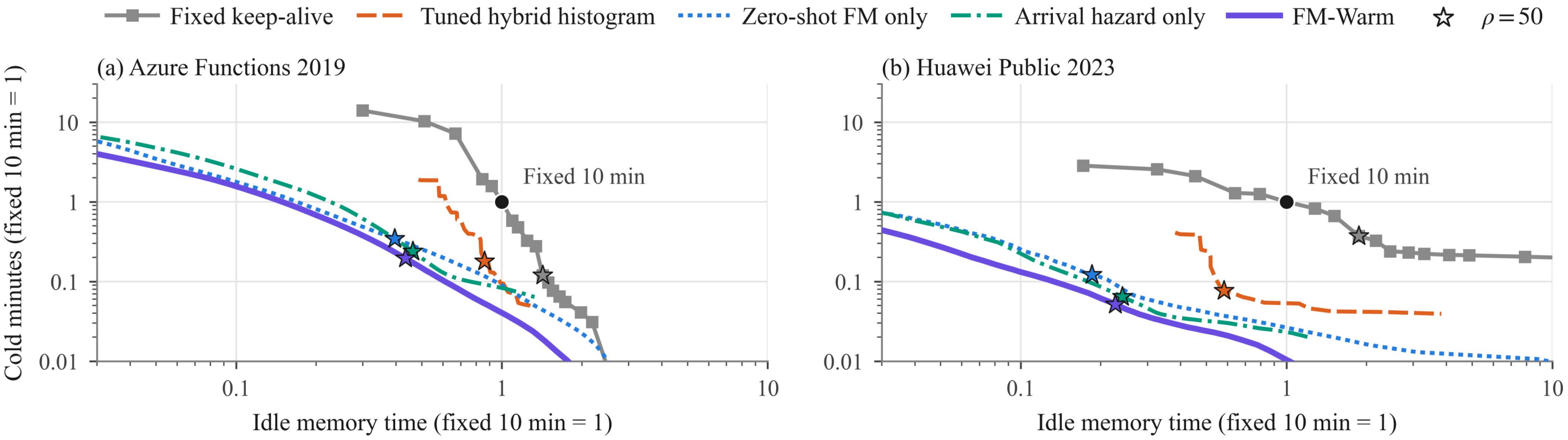

Fig. 2. Cold minutes summed over all applications against idle memory on the test days. Each curve sweeps the parameter of one policy, and lower left is better. For the hybrid histogram the curve joins the best of all 450 configurations. Stars mark the operating points chosen for $\rho = 50$.

TABLE II. CONTRIBUTION OF EACH COMPONENT

| Configuration | Azure | Huawei |
| --- | --- | --- |
| Warm if median forecast is at least 1 | 7.913 | 2.948 |
| Rule (2) on the invocation probability | 0.919 | 1.868 |
| + global recalibration | 0.822 | 1.334 |
| + four-day binary context | 0.711 | 0.600 |
| + fusion with the hazard, (6) | 0.587 | 0.380 |
| + online bias, (7) and (8) | 0.530 | 0.361 |

Table III varies checkpoint, context, and refresh interval. C3 stands for Chronos-3, sizes are parameter counts of the loaded checkpoints, and costs are ratios after recalibration without fusion or bias. For Chronos-3-small, four days of context instead of one lower the ratio from 0.824 to 0.711 on Azure and from 1.359 to 0.600 on Huawei. Moving from 25M to 473M parameters with one day of context gives much less, from 0.865 to 0.811 and from 1.438 to 1.321. Refreshing Chronos-3-tiny every minute instead of every hour also lowers its ratio from 0.865 to 0.641 and from 1.438 to 1.023, but takes about 55 times as much GPU time.

## *C. Which Applications Benefit*

We group applications by their behavior on the training days. Timers have a coefficient of variation of inter-arrival times of at most 0.2 and are split at a median gap of four hours. Of the rest, rhythmic applications have an autocorrelation peak of at least 0.3, bursty ones are active in at least 5% of the minutes, and the remainder are sparse. Those active in at least 90% are omitted, as they cause less than 1% of the histogram's cost at $\rho = 50$.

TABLE III. ZERO-SHOT FORECASTERS WITH BINARY INPUT

| Model | Size (M) | Context | Refresh | GPU time (ms/app/day) | Azure | Huawei |
| --- | --- | --- | --- | --- | --- | --- |
| Bolt-small | 48 | 1 day | 60 min | 3.3 | 1.610 | 2.227 |
| Chronos-2 | 119 | 1 day | 60 min | 16.9 | 0.869 | 1.825 |
| C3-tiny | 25 | 1 day | 60 min | 1.5 | 0.865 | 1.438 |
| C3-tiny | 25 | 1 day | 10 min | 8.2 | 0.737 | 1.203 |
| C3-tiny | 25 | 1 day | 1 min | 81.7 | 0.641 | 1.023 |
| C3-tiny | 25 | 4 days | 60 min | 5.5 | 0.792 | 1.186 |
| C3-small | 156 | 1 day | 60 min | 11.5 | 0.824 | 1.359 |
| C3-small | 156 | 1 day | 10 min | 65.8 | 0.712 | 1.168 |
| C3-small | 156 | 4 days | 60 min | 43.9 | 0.711 | 0.600 |
| C3-base | 473 | 1 day | 60 min | 37.9 | 0.811 | 1.321 |

Fig. 3 shows that the two signals fail in different places. The foundation model costs less than the hazard on rhythmic applications, clearly so only on Azure, but performs poorly on timers with long periods, at 1.46 and 9.71 times the cost of the tuned histogram. The hazard handles these timers well, at 0.51 and 0.33, and FM-Warm stays close to it, at 0.51 and 0.36. FM-Warm has the lowest cost in the other four classes. Paired 95% intervals confirm this except on the bursty and sparse classes of Huawei, which contain only 6 and 27 functions and should be interpreted with caution. Choosing the best policy per class on validation data lowers the overall ratio only to 0.523 and 0.347, so we add no gate.

### D. Forecast Error and Decision Cost

We compare metrics on eight hourly forecasters of raw counts, namely six foundation models, the linear model, and a seasonal naive forecast. The Spearman correlation between median MASE and decision cost after recalibration is −0.05 on Azure and 0.12 on Huawei, with exact permutation p-values of 0.93 and 0.79. For the Brier score it is 0.95 and 1.00, with p-values of 0.001 and below 0.001. Over all 28 predictors and variants in this study, many of them related, it is 0.85 and 0.95. These results hold only for the evaluated forecasters.

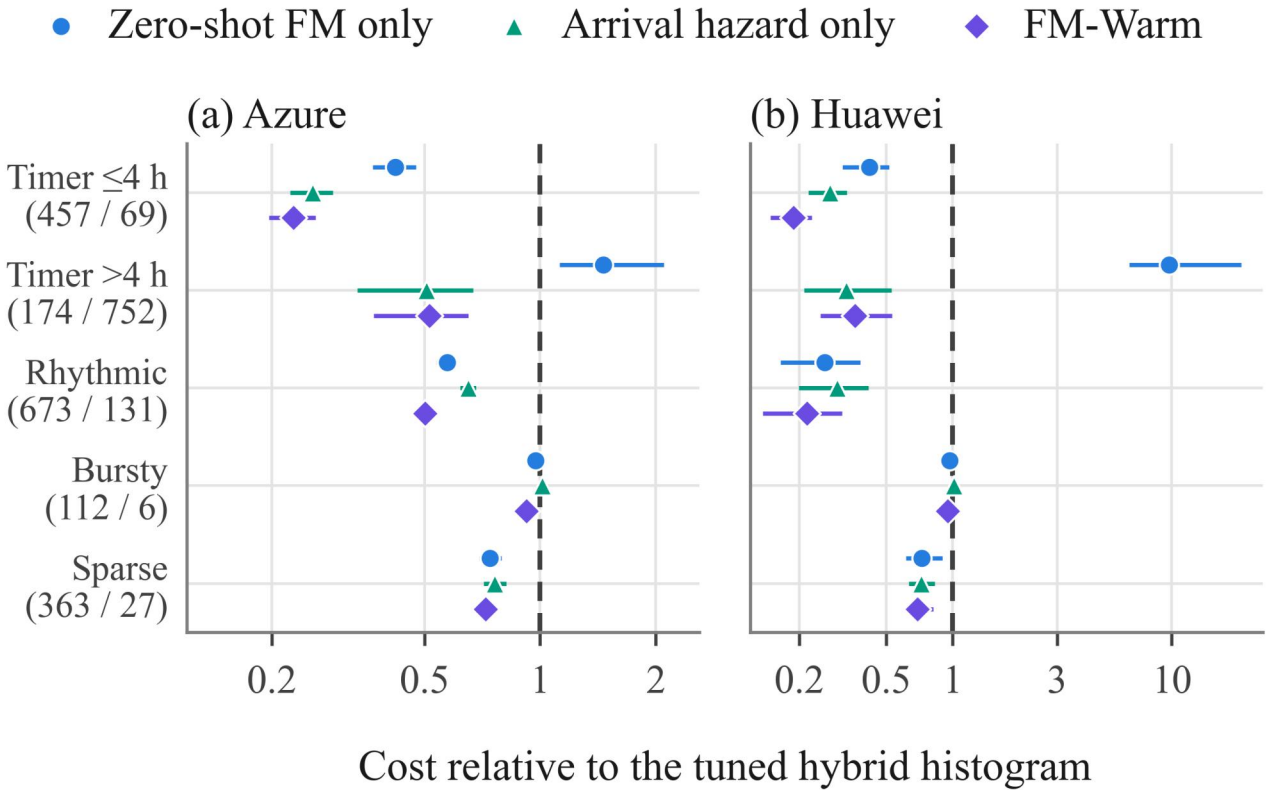

Fig. 3. Geometric-mean cost per application class with 95% bootstrap intervals. Numbers of applications are given as (Azure / Huawei).

### E. Tracking a Target

Fig. 4 evaluates (9) with the fused probability on applications with at least 20 active test minutes, 1,483 in Azure and 168 in Huawei. For a target of 5%, the mean achieved rate is 4.8% and 4.5%, and the 10th to 90th percentiles of the applications span 4.0% to 5.4% and 2.7% to 5.2%. If the threshold is updated every minute, as in the original conformal scheme, the mean rises to 21.7% and 15.0%. The median application then lies at 2.5% and 1.6%, while at least one in ten Azure applications is always cold.

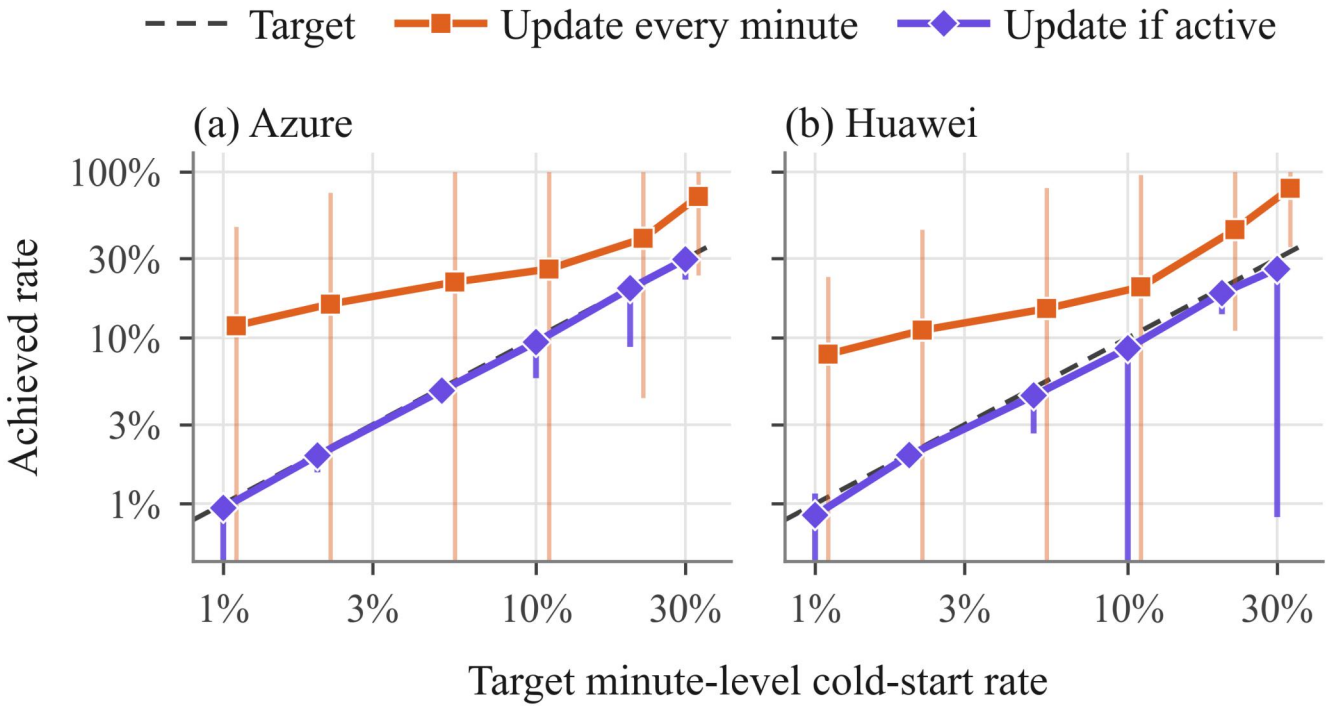

Fig. 4. Achieved minute-level cold-start rate for targets from 1% to 30%. Markers are means over applications, and bars span the 10th to 90th percentiles, cut at the lower axis limit.

### F. Overhead and Limitations

With a four-day context, one forecast takes 1.83 ms of GPU computation per application. The aggregate GPU computation time is 3.66 s per hourly refresh of all 2,000 Azure applications. The forecasting loop, including conversion to probabilities, takes 3.67 s of wall time. Data loading and serving are excluded.

The cost model omits the effects listed in Section III-A and treats all cold starts as equally costly. LightGBM was fitted to three days of targets and might improve with more. The fitted scalars were tested only on the week after validation, so their long-term stability remains to be evaluated. Traces also do not capture memory pressure or scheduling delays.

## VI. CONCLUSION

Zero-shot forecasts can support serverless keep-alive decisions, but not through their point values. They need several days of context, calibration into invocation probabilities, and the arrival statistics of each application. FM-Warm combines these with three globally fitted scalars per trace and one online bias per application. Under a minute-level cost model it lowers the geometric-mean cost by 47% on the Azure trace and 64% on the Huawei trace relative to a tuned hybrid histogram. A fusion with a model trained on the platform performs comparably. Among the evaluated forecasters, the Brier score is a far better guide to decision cost than MASE. Future work will test FM-Warm in live operation.